%% file: main.tex
\documentclass[runningheads]{llncs}

\usepackage{eccv}

\usepackage{eccvabbrv}
\usepackage{graphicx}
\usepackage{booktabs}
\usepackage{amsmath}
\usepackage{array}
\usepackage{tabularx}
\usepackage{hyperref}

\newcommand{\maincite}[1]{\cite{#1}}

\input{macros}

\input{paper_numbers}

\begin{document}

% Main message:
% LoRA merge interference should be analyzed by the functional roles of
% attention components, not only by homogeneous weight-space proxies.
% Output-side deviations are more strongly associated with degradation, and
% forward interventions identify output-side perturbation as a concrete target
% for future role-aware merge rules.

\title{Not All Attention Weights Interfere Alike:\texorpdfstring{\\}{ }A Role-Aware Analysis of LoRA Merging}

% Alternative titles:
% From Weight-Space Interference to Circuit-Level Failure in ViT LoRA Merging
% Diagnosing ViT LoRA Merge Failures through QK/OV Circuit Deviations

\titlerunning{A Role-Aware Analysis of LoRA Merging}

\author{Yuma Sano \and Takashi Matsubara}
\authorrunning{Y. Sano and T. Matsubara}
\institute{Hokkaido University, Hokkaido, Japan\\
\email{sano.yuma.c4@elms.hokudai.ac.jp, matsubara@ist.hokudai.ac.jp}
}

\maketitle

\input{sections/00_abstract}
\input{sections/01_introduction}
\input{sections/02_setup}
\input{sections/03_tc_ov_diagnostic}
\input{sections/06_conclusion}

\input{sections/07_acknowledgements}

\bibliographystyle{splncs04}
\bibliography{refs}

\clearpage
\appendix
% Keep appendix PDF destinations distinct from the main sections.
\renewcommand{\theHsection}{appendix.\Alph{section}}
\input{sections/a_measure_definitions}

\end{document}

%% file: macros.tex
\newcommand{\clipvitb}{CLIP ViT-B/32}

%% file: paper_numbers.tex
\newcommand{\TCOVTopDrop}{0.347}
\newcommand{\TCQKTopDrop}{0.015}

\newcommand{\TCOVLocalizedDrop}{\TCOVTopDrop}
\newcommand{\TCQKLocalizedDrop}{\TCQKTopDrop}
\newcommand{\TCQLocalizedDrop}{0.040}
\newcommand{\TCKLocalizedDrop}{-0.010}
\newcommand{\TCVLocalizedDrop}{0.304}
\newcommand{\TCOLocalizedDrop}{0.385}
\newcommand{\TCQLocalizedDropCI}{[-0.194,\,0.296]}
\newcommand{\TCKLocalizedDropCI}{[-0.244,\,0.246]}
\newcommand{\TCQKLocalizedDropCI}{[-0.217,\,0.269]}
\newcommand{\TCVLocalizedDropCI}{[0.121,\,0.478]}
\newcommand{\TCOLocalizedDropCI}{[0.200,\,0.553]}
\newcommand{\TCOVLocalizedDropCI}{[0.167,\,0.517]}

\newcommand{\ParamProjectionPullDrop}{0.059}
\newcommand{\ParamNormDominanceDrop}{0.112}
\newcommand{\ParamSignTakeoverDrop}{0.070}
\newcommand{\ParamProjectionPullDropCI}{[-0.132,\,0.234]}
\newcommand{\ParamNormDominanceDropCI}{[0.006,\,0.224]}
\newcommand{\ParamSignTakeoverDropCI}{[-0.117,\,0.280]}

\newcommand{\MatrixCoverageDeficitDrop}{0.081}
\newcommand{\MatrixOtherLeakDrop}{0.027}
\newcommand{\MatrixSpectralConcentrationDrop}{0.179}
\newcommand{\MatrixCoverageDeficitDropCI}{[-0.065,\,0.236]}
\newcommand{\MatrixOtherLeakDropCI}{[-0.194,\,0.261]}
\newcommand{\MatrixSpectralConcentrationDropCI}{[0.060,\,0.301]}

\newcommand{\DeploySVDErrorGap}{0.540}
\newcommand{\DeploySVDErrorAbsGap}{0.607}

%% file: sections/00_abstract.tex
\begin{abstract}
Merging LoRA adapters can degrade task performance when
task-specific updates conflict. We study this merge degradation by separating
attention weights according to their functional roles, rather than 
measuring weight updates homogeneously. Using public \clipvitb{} LoRA
adapter merges for image classification, we compare role-aware deviations
within attention with conventional measures that do not distinguish functional
roles. We find that output-side attention deviations are more strongly
associated with degradation than these conventional measures. Forward
interventions that separately replace routing-side and output-side components
further show that the output-side component is more directly tied to
degradation. These results identify output-side attention perturbation as a
concrete control target for future merge rules that account for attention roles.
\keywords{LoRA merging \and Vision transformers \and Attention roles}
\end{abstract}

%% file: sections/01_introduction.tex
\section{Introduction}
\label{sec:intro}

Low-Rank Adaptation (LoRA) specializes a pretrained model with compact low-rank
update modules, commonly called LoRA adapters, while keeping pretrained weights
fixed~\cite{lora}. Merging these adapters combines multiple task
updates into a single merged adapter without joint retraining, enabling
multi-task deployment. However, models using merged adapters often suffer uneven
degradation across tasks. Prior work studies this using weight-space measures for
task-vector direction conflict, norm imbalance, sign disagreement, subspace
coverage, spectral concentration, and conflicts induced by the low-rank
parameterization~\cite{task_arithmetic,task_alignment_proxy,ties_merging,dare,knots,core_merging,ctm_merging,pico,adamerging,isotropic_merging,dc_merge,adaptive_weight_disentanglement,osrm}.

These views are complementary: they capture degradation at different levels of
abstraction, from parameter-level conflicts to matrix/subspace structure.
However, they typically do not distinguish the model function served by the
updated weight component. Recent methods introduce non-uniformity based on where
an update is placed or how it is parameterized, such as layer-wise coefficients
or gates~\cite{adamerging,tada_merging} and separate treatments of the two LoRA
matrices~\cite{pico,nsc_merging}. In contrast, we ask what function the updated
weight component serves. In Transformer attention, QK circuits control routing,
whereas OV circuits control what is written back to the residual
stream~\cite{transformer_attention,transformer_circuits,glmc_2025}.

As motivating evidence, Table~\ref{tab:hierarchical_diagnostic_map}
compares standard weight-space measures with role-aware deviations within
attention. 
Output-side attention deviations show stronger associations with degradation than
measures that treat updates homogeneously. This motivates our second analysis:
we perform forward interventions on the QK and OV components to examine which function is more
directly tied to degradation.

\input{tables/table_hierarchical_diagnostic_map}

We provide a role-aware analysis of merge degradation and identify output-side
attention perturbation as a control target for future merge rules, rather than
proposing a deployable merging algorithm.

%% file: tables/table_hierarchical_diagnostic_map.tex
\begin{table}[t]
    \centering
    \caption{Hierarchical analysis map.}
    \label{tab:hierarchical_diagnostic_map}
    \scriptsize
    \setlength{\tabcolsep}{2.0pt}
    \renewcommand{\arraystretch}{0.92}
    \providecommand{\RhoCI}[2]{#1\,{\tiny #2}}
    \begin{minipage}{\linewidth}
    \begin{tabularx}{\linewidth}{@{}>{\raggedright\arraybackslash}p{0.19\linewidth}>{\raggedright\arraybackslash}p{0.29\linewidth}>{\raggedright\arraybackslash}p{0.27\linewidth}>{\raggedleft\arraybackslash}p{0.21\linewidth}@{}}
        \toprule
        Level & Hypothesis & Example measure & \shortstack[r]{Spearman \(\rho\)\\{\tiny [95\% CI]}} \\
        \midrule
        Parameter &
        direction conflict &
        projection pull &
        \RhoCI{\ParamProjectionPullDrop{}}{\ParamProjectionPullDropCI{}} \\
         &
        norm dominance &
        norm dominance &
        \RhoCI{\ParamNormDominanceDrop{}}{\ParamNormDominanceDropCI{}} \\
         &
        sign conflict &
        sign takeover &
        \RhoCI{\ParamSignTakeoverDrop{}}{\ParamSignTakeoverDropCI{}} \\
        \midrule
        Matrix/Subspace &
        shared-space gap &
        subspace coverage deficit &
        \RhoCI{\MatrixCoverageDeficitDrop{}}{\MatrixCoverageDeficitDropCI{}} \\
         &
        out-of-task leakage &
        other-specific leakage &
        \RhoCI{\MatrixOtherLeakDrop{}}{\MatrixOtherLeakDropCI{}} \\
         &
        spectral concentration &
        spectral concentration &
        \RhoCI{\MatrixSpectralConcentrationDrop{}}{\MatrixSpectralConcentrationDropCI{}} \\
        \midrule
        \textbf{Function (Attention)} &
        routing-side deviation &
        \begin{tabular}[t]{@{}l@{}}
            Q deviation\\
            K deviation\\
            QK deviation
        \end{tabular} &
        \begin{tabular}[t]{@{}r@{}}
            \RhoCI{\TCQLocalizedDrop{}}{\TCQLocalizedDropCI{}}\\
            \RhoCI{\TCKLocalizedDrop{}}{\TCKLocalizedDropCI{}}\\
            \RhoCI{\TCQKLocalizedDrop{}}{\TCQKLocalizedDropCI{}}
        \end{tabular} \\
         &
        output-side deviation &
        \begin{tabular}[t]{@{}l@{}}
            V deviation\\
            O deviation\\
            OV deviation
        \end{tabular} &
        \begin{tabular}[t]{@{}r@{}}
            \RhoCI{\TCVLocalizedDrop{}}{\TCVLocalizedDropCI{}}\\
            \textbf{\RhoCI{\TCOLocalizedDrop{}}{\TCOLocalizedDropCI{}}}\\
            \RhoCI{\TCOVLocalizedDrop{}}{\TCOVLocalizedDropCI{}}
        \end{tabular} \\
        \bottomrule
    \end{tabularx}
    \end{minipage}
    \caption*{\scriptsize The hypotheses come from prior work, but most measures are defined in this study. Brackets show 95\% confidence intervals from the bootstrap in Sec.~\ref{sec:role-aware-analysis}. Appendix~\ref{app:measure-definitions} gives formulas and sources.}
\end{table}

%% file: sections/02_setup.tex
\section{Experimental Design}
\label{sec:setup}

\subsection{Evaluation Setting}
We use public CLIP ViT-B/32~\cite{clip,vit} LoRA adapters targeting attention
modules~\cite{knots}. The eight tasks are Cars~\cite{stanford_cars}, DTD~\cite{dtd},
EuroSAT~\cite{eurosat}, GTSRB~\cite{gtsrb}, MNIST~\cite{mnist},
RESISC45~\cite{resisc45}, SUN397~\cite{sun397}, and SVHN~\cite{svhn}.
They give $\binom{8}{2}=28$ unordered pairs. For
each pair, we evaluate 22 merge variants
spanning Task Arithmetic~\cite{task_arithmetic}, TIES~\cite{ties_merging},
DARE~\cite{dare}, KnOTS~\cite{knots}, Core Space
merging~\cite{core_merging}, CtM~\cite{ctm_merging}, PiCO~\cite{pico}, and
their variants. We test each variant in two forms: the full merged update and
its compressed adapter. We evaluate each result on both tasks in the pair. This
gives $28\times22\times2\times2=2464$ rows.
For an evaluation row on task $t$, let $E_t$ denote the task-specific
adapter for $t$, and let $M$ denote the merged adapter. Merge degradation is
the accuracy drop from $E_t$ to $M$:
\[
d(M,t) = \mathrm{Acc}(E_t,t) - \mathrm{Acc}(M,t).
\]

\subsection{Role-Aware Attention Analysis}
\label{sec:role-aware-analysis}
We group merge-interference hypotheses into parameter, matrix/subspace, and
function levels. Parameter-level measures treat LoRA updates as homogeneous
coordinate vectors, so they test direction conflict, norm imbalance, and sign
disagreement. Matrix/subspace-level measures treat LoRA updates as low-rank linear
operators, so they test shared-subspace coverage, other-task leakage, and spectral concentration. 
At the function level, we use role-aware deviations within attention:
task-conditioned differences between the merged adapter and the task-specific
adapter, measured separately for individual projections Q/K/V/O
and for QK/OV matrices.
The hypotheses come from prior work, but most measures are defined in this
study. Appendix~\ref{app:measure-definitions} gives their formulas and sources.

We compute Spearman correlations between each measure and merge degradation $d(M,t)$ 
over all pair-method-task rows across both weight representations.
We use 5,000 bootstrap~\cite{pigeonhole_bootstrap} samples to compute
percentile confidence intervals at the 95\% level. For each sample, we draw task pairs and merge methods
independently with replacement. For every selected pair and method, we retain
both forms of the merged weights and evaluate both tasks.

\subsection{Forward QK/OV Intervention}
The correlations suggest where degradation appears, but they do not isolate
the effect of each part. We therefore replace QK and OV separately and measure
the damage caused by each replacement. We build intervention variants in which
the QK and OV components are independently taken from base weights,
the task-specific adapter, or the merged adapter.
The merged adapter is produced, for each row, by merging the task-specific adapter 
with the adapter for the other task according to the row's merge method.
The main interventions start from the task-specific adapter and replace either its
QK component or its OV component with the corresponding component from the merged
adapter, yielding merged-QK-only, merged-OV-only, and both-merged variants.
We also replace QK, OV, or both with their base weights as controls.

We evaluate each intervention over all 2,464 rows. We report its task accuracy
and, following Representation Surgery~\cite{representation_surgery}, the mean
\(L_1\) distance between its unnormalized image representations and those of
the task-specific model.

%% file: sections/03_tc_ov_diagnostic.tex
\section{Results}
\label{sec:results}
\label{sec:tc-ov}

\subsection{Role-aware deviations reveal output-side degradation}

Table~\ref{tab:hierarchical_diagnostic_map} compares Spearman correlations between
merge degradation and each measure across levels. 
Conventional measures that do not distinguish functional roles show at most
modest correlations with merge degradation.
Among the parameter- and matrix/subspace-level measures, spectral concentration
provides the strongest signal.

In contrast, role-aware deviations within attention reveal a clearer output-side
pattern. Deviations in V, O, and OV correlate more strongly with degradation 
than these conventional measures. Routing-side deviations in Q, K, and QK show 
little correlation in the same setting. This suggests that the degradation caused by 
LoRA merging is more visible when updates are decomposed by their functional roles, 
and in particular when output-side deviations are measured.

\subsection{Output-side intervention causes greater damage}
\input{tables/table_circuit_addition_intervention}

Table~\ref{tab:circuit-addition} reports interventions over all evaluation
rows, without selecting cases by deviation.

Replacing OV in the task-specific adapter with merged OV causes a larger loss
in accuracy than replacing QK with merged QK. The image representations show
the same order: OV replacement produces a larger \(L_1\) distance from the
task-specific model. The effect is therefore visible both in predictions and
in the representation before classification. This pattern also holds for both
dense weights and LoRA adapters, so it is not tied to one form of the merged
weights.

This asymmetry is consistent with the functions of QK and OV. QK changes how
information is routed, whereas OV changes what attention writes to the residual
stream. This suggests that OV is a key target for controlling merge degradation, 
since errors in OV propagate more directly to later blocks and affect both representations and final decisions.

%% file: tables/table_circuit_addition_intervention.tex
\providecommand{\BaseCell}{Base}
\providecommand{\ExpertCell}{\textcolor{ForestGreen}{Task-specific}}
\providecommand{\MergedCell}{\textcolor{BrickRed}{Merged}}
\providecommand{\AccDrop}[2]{#1{\tiny\,(-#2)}}

\begin{table}[t]
    \centering
    \scriptsize
    \setlength{\tabcolsep}{1.8pt}
    \renewcommand{\arraystretch}{1.02}
    \caption{QK/OV intervention over all fixed-coefficient cases.}
    \label{tab:circuit-addition}
    \begin{tabular*}{\linewidth}{@{\extracolsep{\fill}}llcccc@{}}
        \toprule
        QK component & OV component
        & \multicolumn{2}{c}{Acc. [\%] \(\uparrow\)}
        & \multicolumn{2}{c}{Image \(L_1\) dist. \(\downarrow\)} \\
        \cmidrule(lr){3-4}\cmidrule(lr){5-6}
        & & Dense & LoRA & Dense & LoRA \\
        \midrule
        \BaseCell & \BaseCell
        & 48.2 & 48.2
        & 0.268 & 0.268 \\
        \midrule
        \BaseCell & \ExpertCell
        & 71.1 & 71.1
        & 0.078 & 0.078 \\
        \ExpertCell & \BaseCell
        & 54.9 & 54.9
        & 0.208 & 0.208 \\
        \ExpertCell & \ExpertCell
        & 84.3 & 84.3
        & 0.000 & 0.000 \\
        \midrule
        \MergedCell & \ExpertCell
        & \AccDrop{79.8}{4.5} & \AccDrop{79.8}{4.5}
        & 0.034 & 0.034 \\
        \ExpertCell & \MergedCell
        & \AccDrop{64.1}{20.1} & \AccDrop{63.7}{20.6}
        & 0.099 & 0.100 \\
        \MergedCell & \MergedCell
        & \AccDrop{61.8}{22.5} & \AccDrop{61.2}{23.1}
        & 0.126 & 0.127 \\
        \bottomrule
    \end{tabular*}
    \caption*{\scriptsize Results are macro averages over 1,232 cases for each weight representation. Base denotes the base CLIP weights; \textcolor{ForestGreen}{Task-specific} denotes the LoRA adapter for the evaluation task; \textcolor{BrickRed}{Merged} denotes the adapter obtained by merging it with the adapter for the other task. Parentheses show decreases in percentage points from the \textcolor{ForestGreen}{Task-specific}/\textcolor{ForestGreen}{Task-specific} baseline.}
\end{table}

%% file: sections/06_conclusion.tex
\section{Conclusion}
\label{sec:conclusion}

We studied merge degradation through the functional roles of attention updates.
Compared with parameter and matrix/subspace measures, output-side deviations in
V, O, and OV are more strongly associated with degradation.
Forward interventions show that OV replacement causes more damage than QK replacement.
We identify output-side attention perturbation as a control target for future merge rules that account for attention roles, rather than proposing a deployable algorithm.
Our evidence is limited to pairwise merges of LoRA adapters targeting attention modules in CLIP ViT-B/32; broader architectures and larger merge sets remain future work.

%% file: sections/07_acknowledgements.tex
\section*{Acknowledgements}
This study was partly supported by JST BOOST (JPMJBY24H0)
and CREST (JPMJCR24Q5), Japan.
Yuma Sano also gratefully acknowledges a grant from the
Shoshisha Foundation for presenting this work at the
U\&ME Workshop at ECCV 2026.

%% file: sections/a_measure_definitions.tex
\section{Analysis Measure Definitions}
\label{app:measure-definitions}

This section defines the example measures used in Table~\ref{tab:hierarchical_diagnostic_map} and documents their
provenance. The hypothesis labels summarize the views considered in the main paper.
The formulas below define the measures used in our experiments.
We cite the studies that motivate each measure. Unless explicitly noted as
adapted from prior work, the formulas were constructed for this comparison
rather than taken verbatim from prior work.
Although our experiments use task pairs, we define the measures for a set \(S\) of tasks whose adapters are merged, with \(N=|S|\).
For an evaluation task \(t\in S\), let \(R_t=S\setminus\{t\}\) be the set of other tasks.
For measures that require comparison with another task, we compute a value for each \(o\in R_t\) and then aggregate these values.
In the present experiments \(N=2\), so \(R_t\) contains a single task and all set-level definitions reduce exactly to the pairwise quantities used for the reported numbers.

Let \(m\) denote a merge method and \(r\) the weight representation.
We evaluate either the full merged update before refactorization or the rank-\(16\) LoRA adapter obtained after refactorization.
For fixed \(S\), \(m\), and \(r\), let \(\Delta W^M\) denote the effective update that results from merging.
We express this update as a dense matrix for each module that is targeted by LoRA.
Let \(\Delta W^i\) be the effective update of the task-specific adapter for task \(i\), after applying the LoRA scale.
We write \(\mathrm{Drop}(S,m,r,t)\) for the accuracy drop on evaluation task \(t\), relative to its task-specific adapter.
All correlations in Table~\ref{tab:hierarchical_diagnostic_map} are computed over rows for all task pairs, merge methods, evaluation tasks, and both weight representations.
For measures defined for a pair or set of tasks, we assign the same value to each evaluation task.
These measures describe the pair or set as a whole.
Numerical epsilons are fixed constants used only to avoid division by zero; the implementation uses \(\epsilon=10^{-12}\), and near-zero sign entries are excluded with \(\epsilon_{\mathrm{sign}}=10^{-12}\).

\subsection{Aggregation Over Other Tasks}

For any pairwise quantity \(g_{t\leftarrow o}\) that compares evaluation task \(t\) with another task \(o\in R_t\), we define the weighted mean aggregate
\begin{equation}
G_t^{\mathrm{mean}}(S,m,r)=
\frac{\sum_{o\in R_t} w_{t,o}\,g_{t\leftarrow o}}
{\sum_{o\in R_t} w_{t,o}+\epsilon}.
\end{equation}
When useful, we also consider the worst-other aggregate
\begin{equation}
G_t^{\max}(S,m,r)=\max_{o\in R_t} g_{t\leftarrow o}.
\end{equation}
We use the weighted mean unless otherwise specified.
When \(N=2\), \(R_t\) has one element, so \(G_t^{\mathrm{mean}}=G_t^{\max}=g_{t\leftarrow o}\), and the reported pairwise values are unchanged.

\subsection{Parameter Level}

At the parameter level, we flatten the effective updates \(\Delta W^i\) and \(\Delta W^M\) into vectors.

\noindent\textbf{Projection pull.}
\paragraph{Motivation and provenance.}
Projection pull operationalizes prior views of directional conflict between
task updates~\maincite{adaptive_weight_disentanglement,dc_merge}. The specific
measure below was constructed for our common diagnostic setting.
For each \(o\in R_t\), define
\begin{equation}
e_t=\Delta W^M-\Delta W^t,\qquad
v_{t,o}=\Delta W^o-\Delta W^t .
\end{equation}
The pull of the merge error toward the update for task \(o\) is
\begin{equation}
\mathrm{pull}_{t\leftarrow o}=
\left[
\frac{\langle e_t,v_{t,o}\rangle}{\lVert v_{t,o}\rVert_2^2+\epsilon}
\right]_+,
\qquad [x]_+=\max(x,0).
\end{equation}
We aggregate projection pull over the other tasks using weights \(w_{t,o}^{\mathrm{pull}}=\lVert v_{t,o}\rVert_2^2\):
\begin{equation}
\mathrm{pull}_t(S,m,r)=
\frac{\sum_{o\in R_t} w_{t,o}^{\mathrm{pull}}\,
\mathrm{pull}_{t\leftarrow o}}
{\sum_{o\in R_t} w_{t,o}^{\mathrm{pull}}+\epsilon}.
\end{equation}
When \(N=2\), this gives the projection pull reported for task pairs.
Table~\ref{tab:hierarchical_diagnostic_map} uses this measure to represent directional conflict at the parameter level.

\noindent\textbf{Norm dominance.}
\paragraph{Motivation and provenance.}
Norm dominance is motivated by prior observations that an average update can favor tasks whose updates have larger norms and introduce
asymmetry across tasks~\maincite{task_alignment_proxy}. The retention-based
measure below was constructed for this study and is not the task-alignment
proxy proposed there.
First define the signed and absolute retention of task \(i\):
\begin{equation}
\tilde r_i=
\frac{\langle \Delta W^M,\Delta W^i\rangle}
{\lVert\Delta W^i\rVert_2^2+\epsilon},
\qquad
r_i=|\tilde r_i|.
\end{equation}
For each unordered task pair \(\{i,j\}\subset S\),
\begin{equation}
D_{i,j}^{\mathrm{norm}}=
\frac{|r_i-r_j|}{r_i+r_j+\epsilon}.
\end{equation}
Let \(\mathcal{P}(S)\) be the set of unordered task pairs in \(S\).
Averaging norm dominance over these pairs gives
\begin{equation}
D_{\mathrm{norm}}^{\mathrm{mean}}(S,m,r)=
\frac{1}{|\mathcal{P}(S)|}
\sum_{\{i,j\}\in\mathcal{P}(S)}
D_{i,j}^{\mathrm{norm}},
\end{equation}
with optional max aggregate
\begin{equation}
D_{\mathrm{norm}}^{\max}(S,m,r)=
\max_{\{i,j\}\in\mathcal{P}(S)}
D_{i,j}^{\mathrm{norm}}.
\end{equation}
We report the mean version unless otherwise specified.
When \(N=2\), \(\mathcal{P}(S)\) contains only \(\{a,b\}\), so this gives the norm dominance reported for task pairs.
The resulting value describes the pair or set as a whole and is shared by its evaluation tasks.

\noindent\textbf{Sign takeover.}
\paragraph{Motivation and provenance.}
Sign takeover operationalizes sign conflict motivated by
TIES-Merging~\maincite{ties_merging}. The measure below is not the TIES
sign-election rule; it quantifies whether the merged update opposes the
evaluation-task update on conflicting coordinates.
For each evaluation task \(t\) and other task \(o\in R_t\), define conflict coordinates
\begin{equation}
\Omega_{t,o}=
\left\{
c:\mathrm{sign}(\Delta W^t_c)
\mathrm{sign}(\Delta W^o_c)<0
\right\},
\end{equation}
excluding near-zero entries as in the implementation.
For coordinate \(c\in\Omega_{t,o}\), define
\begin{align}
w_c&=\min(|\Delta W^t_c|,|\Delta W^o_c|),\\
I_c&=\mathbf{1}\!\left[
\mathrm{sign}(\Delta W^M_c)\mathrm{sign}(\Delta W^t_c)<0
\ \wedge\ |\Delta W^M_c|>\epsilon_{\mathrm{sign}}
\right].
\end{align}
We compute weighted sign takeover for this pair as
\begin{equation}
T_{t\leftarrow o}=
\frac{\sum_{c\in\Omega_{t,o}} w_c I_c}
{\sum_{c\in\Omega_{t,o}} w_c+\epsilon},
\qquad
W_{t,o}=\sum_{c\in\Omega_{t,o}} w_c .
\end{equation}
The multi-task aggregate is
\begin{equation}
T_t(S,m,r)=
\frac{\sum_{o\in R_t} W_{t,o}T_{t\leftarrow o}}
{\sum_{o\in R_t} W_{t,o}+\epsilon}.
\end{equation}
Rows without valid sign-conflict mass are assigned \(0\) and marked invalid in
the implementation. Correlations use the all-row version, which retains these
rows at \(0\); no such rows occurred in the reported run.
When \(N=2\), this reduces to the weighted sign takeover reported for task pairs.
Table~\ref{tab:hierarchical_diagnostic_map} uses this measure to represent sign conflict at the parameter level.

\subsection{Matrix/Subspace Level}

These measures use only the weights.
They test whether the merged update preserves the subspace of the adapter for the evaluation task, whether the error lies in a subspace associated with the other tasks, and whether the merged update concentrates energy in a few singular directions.
They do not directly measure changes in activations that depend on the input data.

\noindent\textbf{Subspace-coverage deficit.}
\paragraph{Motivation and provenance.}
Subspace-coverage deficit is adapted from the Subspace Alignment Ratio (SAR)
of Marczak et al.~\maincite{isotropic_merging}.
It uses the same projection onto the left singular subspace and the same threshold of \(0.05\) for the relative Frobenius residual.
We report \(1-\mathrm{SAR}^2\), so larger values indicate worse coverage.
Related work also emphasizes preserving shared and task-specific
subspaces~\maincite{knots,core_merging}.
For each module \(j\), write \(T_j=\Delta W^t_j\) for the task-specific adapter of the evaluation task and \(\Delta W^M_j\) for the merged update.
Let
\begin{equation}
\Delta W^M_j
=U_M S_M V_M^\top
\end{equation}
denote its SVD.
We choose the retained rank \(r_j\) as the smallest rank satisfying
\begin{equation}
\left\lVert \Delta W^M_j-
U_{M,r_j}U_{M,r_j}^{\top}\Delta W^M_j\right\rVert_F
\leq 0.05\left\lVert\Delta W^M_j\right\rVert_F,
\end{equation}
and let \(U_{M,r_j}\) contain the left singular vectors that are retained.
We measure coverage by projecting the update for the evaluation task onto this subspace:
\begin{equation}
\mathrm{cov}_{L,j} =
\frac{\lVert U_{M,r_j}U_{M,r_j}^\top T_j\rVert_F^2}
{\lVert T_j\rVert_F^2+\epsilon},
\qquad
\mathrm{deficit}_{L,j}=1-\mathrm{cov}_{L,j}.
\end{equation}
Apart from the numerical stabilizer \(\epsilon\), the module-level coverage is
\(\mathrm{SAR}^2\), so the reported deficit is \(1-\mathrm{SAR}^2\).
Module values are aggregated with weights \(\lVert T_j\rVert_F^2\), matching the reported implementation.
This definition does not require comparison with another task and is unchanged for \(N>2\):
\begin{equation}
\mathrm{coverage\_deficit}(S,m,r,t)
=1-\mathrm{coverage}_L(\Delta W^M,\Delta W^t).
\end{equation}
For \(N=2\), this definition gives the deficit in subspace coverage reported in Table~\ref{tab:hierarchical_diagnostic_map}.
It measures preservation of the subspace of the task-specific adapter for the evaluation task.

\noindent\textbf{Other-specific leakage.}
\paragraph{Motivation and provenance.}
Other-specific leakage operationalizes prior views of out-of-task or
cross-task interference~\maincite{osrm}. The residual-subspace projection below
was constructed for this study.
For module \(j\) and evaluation task \(t\), let
\begin{equation}
T_j=\Delta W^t_j,
\qquad
E_j=\Delta W^M_j-T_j.
\end{equation}
Let \(U_T\) contain the left singular vectors of \(T_j\) that are retained using the same threshold for the relative Frobenius residual as above.
For each other task \(o\in R_t\), write \(O_{o,j}=\Delta W^o_j\), and remove the subspace of the task-specific adapter for the evaluation task:
\begin{equation}
O^{\mathrm{res},L}_{o|t,j}=(I-U_TU_T^\top)O_{o,j}.
\end{equation}
To combine the information from the other tasks, we concatenate
\(\{O^{\mathrm{res},L}_{o|t,j}:o\in R_t\}\) along the column dimension.
We retain the left singular vectors of this matrix and denote the resulting basis by \(U_{R_t|t,j}\).
We use the same threshold of \(0.05\) for the relative Frobenius residual as for subspace coverage.
We quantify how much of the error after merging lies in this subspace:
\begin{equation}
\mathrm{leak}_{L,j} =
\frac{\lVert U_{R_t|t,j}U_{R_t|t,j}^{\top}E_j\rVert_F^2}
{\lVert T_j\rVert_F^2+\epsilon}.
\end{equation}
For aggregation, we sum the numerators across modules and normalize by the total energy in the updates for the evaluation task, as in the implementation.
When \(N=2\), there is only one other task.
The subspace above therefore reduces to the one obtained from that task's residual update.
This measure describes the error in the weights that lies in subspaces associated with other tasks.
It does not directly measure changes in activations that depend on the input data.

\noindent\textbf{Spectral concentration.}
\paragraph{Motivation and provenance.}
Spectral concentration operationalizes prior views that energy concentration
in a small number of singular directions is related to merge
degradation~\maincite{isotropic_merging,pico,dc_merge}. The entropy-based
concentration measure below was constructed for our comparison.
For each module \(j\), let \(\sigma_{j,i}\) be singular values of \(\Delta W^M_j\) and
\begin{equation}
p_{j,i}=\frac{\sigma_{j,i}^2}
{\sum_q\sigma_{j,q}^2+\epsilon}.
\end{equation}
This statistic uses all singular values that are numerically positive, without the rank truncation used for the subspace measures above.
The normalized spectral entropy and concentration are
\begin{equation}
H_j=
\frac{-\sum_{i:p_{j,i}>0} p_{j,i}\log p_{j,i}}{\log n_j},
\qquad
\mathrm{conc}_j=1-H_j ,
\end{equation}
where \(n_j\) is the number of singular values that are numerically positive.
When \(n_j\leq 1\), the implementation sets \(\mathrm{conc}_j=1\) directly
(equivalently, \(H_j=0\)), avoiding the undefined normalization by \(\log n_j\).
Table~\ref{tab:hierarchical_diagnostic_map} reports the unweighted module mean,
\begin{equation}
\mathrm{conc}_{\mathrm{mean}} =
\frac{1}{|\mathcal{J}|}
\sum_{j\in\mathcal{J}}\mathrm{conc}_j .
\end{equation}
We also compute an auxiliary energy-weighted variant,
\begin{equation}
\mathrm{conc}_{\mathrm{ew}} =
\frac{\sum_j \lVert \Delta W^M_j\rVert_F^2\,\mathrm{conc}_j}
{\sum_j \lVert \Delta W^M_j\rVert_F^2+\epsilon}.
\end{equation}
This measure depends on the set of tasks, the merge method, and the weight representation, and is shared by all evaluation tasks.
It applies directly to multi-LoRA merging because it depends only on the final merged update \(\Delta W^M\).
When \(N=2\), it is the same as the current spectral concentration.

\subsection{Function (Attention) Level}

\paragraph{Motivation and provenance.}
The functional grouping follows the circuit decomposition of Transformer
attention into QK and OV roles~\maincite{transformer_circuits,glmc_2025}.
For measurement, we form the corresponding QK and OV matrices from the
base weights and effective updates. The relative-deviation measures below were
constructed for this study.

\noindent\textbf{Q/K/V/O deviation.}
These measures are conditioned on the evaluation task and do not require specifying a single other task.
They therefore naturally extend to multi-LoRA merging.
For an individual projection \(P\in\{\mathrm{Q},\mathrm{K},\mathrm{V},\mathrm{O}\}\), layer \(\ell\), and head \(h\), let \(\Delta W^M_{P,h,\ell}\) and \(\Delta W^t_{P,h,\ell}\) be the head slices of the effective LoRA updates for the merged adapter and the task-specific adapter for the evaluation task, respectively.
For \(P\in\{\mathrm{Q},\mathrm{K},\mathrm{V}\}\), the head slice takes the corresponding output rows; for \(P=\mathrm{O}\), it takes the corresponding input columns.
For each projection, the relative deviation is
\begin{equation}
e^{P}_{h,\ell}(S,m,r,t)=
\frac{\lVert \Delta W^M_{P,h,\ell}
-\Delta W^t_{P,h,\ell}\rVert_F}
{\max(\lVert \Delta W^t_{P,h,\ell}\rVert_F,\epsilon)}.
\end{equation}
We compute both global mean and localized summaries over heads and layers.
For each \((S,m,r,t)\) row, we take the three largest deviations across heads and layers and average them.
Table~\ref{tab:hierarchical_diagnostic_map} reports this localized summary.
These deviations are used for the Q, K, V, and O entries in Table~\ref{tab:hierarchical_diagnostic_map}.

\noindent\textbf{QK/OV deviation.}
For the composed QK and OV functions, we again condition the measures on the evaluation task.
For layer \(\ell\) and head \(h\), the implementation forms the merged matrices
\begin{align}
C^{M}_{\mathrm{OV},h,\ell}
&=
(W^0_{\mathrm{O},h,\ell}+\Delta W^M_{\mathrm{O},h,\ell})
(W^0_{\mathrm{V},h,\ell}+\Delta W^M_{\mathrm{V},h,\ell})
- W^0_{\mathrm{O},h,\ell}W^0_{\mathrm{V},h,\ell},\\
C^{M}_{\mathrm{QK},h,\ell}
&=
(W^0_{\mathrm{Q},h,\ell}+\Delta W^M_{\mathrm{Q},h,\ell})^\top
(W^0_{\mathrm{K},h,\ell}+\Delta W^M_{\mathrm{K},h,\ell})
-(W^0_{\mathrm{Q},h,\ell})^\top W^0_{\mathrm{K},h,\ell}.
\end{align}
The task-specific matrices \(C^{t}_{\mathrm{OV},h,\ell}\) and \(C^{t}_{\mathrm{QK},h,\ell}\) are defined by replacing \(\Delta W^M\) with \(\Delta W^t\) in the same expressions.
For \(X\in\{\mathrm{OV},\mathrm{QK}\}\), we define the relative deviation for each head as
\begin{equation}
e^{X}_{h,\ell}(S,m,r,t)=
\frac{\lVert C^{M}_{X,h,\ell}
-C^{t}_{X,h,\ell}\rVert_F}
{\max(\lVert C^{t}_{X,h,\ell}\rVert_F,\epsilon)}.
\end{equation}
We compute both global mean and localized summaries over heads and layers.
For each \((S,m,r,t)\) row, we take the three largest deviations across heads and layers and average them.
Table~\ref{tab:hierarchical_diagnostic_map} reports this localized summary.
When \(N=2\), this is the QK or OV deviation reported for task pairs.

\section{Forward QK/OV Intervention}
\label{app:forward-intervention}

\subsection{Evaluation Cases and Intervention Variants}

The intervention in Table~\ref{tab:circuit-addition} is evaluated over all
2,464 evaluation rows, with 1,232 rows for each weight representation. Cases
are not selected by their QK or OV deviation.

Each variant independently takes its QK and OV components from Base, the
task-specific adapter, or the merged adapter. Base denotes the base CLIP
weights without a LoRA update. The merged adapter is produced by merging the
task-specific adapter with the adapter for the other task according to the
row's merge method. The classifier head is fixed to that of the evaluation
task.

The first four rows of Table~\ref{tab:circuit-addition} provide Base/task-specific
controls, ending with the task-specific baseline. The final three rows replace
the QK component, the OV component, or both with the corresponding
components from the merged adapter. Modules outside Q/K/V/O use the weights of the task-specific
adapter. This forward intervention is diagnostic rather than a deployable
merge rule.

\section{Rank/Deployability Bottleneck}
\label{app:rank-deployability}

This section examines the compression step between the two weight representations evaluated in Sec.~2.1.
We measure the resulting change in accuracy relative to the full merged model.
The main analysis uses the task-specific model as its reference.
Here, rank measures describe the effect of compression and are not used as main evidence for merge degradation in Table~\ref{tab:hierarchical_diagnostic_map}.

We write \(\Delta W^{M,\mathrm{full}}\) for the full merged update.
For each module, we approximate this update by SVD at rank \(16\).
We aggregate the squared relative errors using weights based on the energy in each update, and then take the square root.
For each task, we define the deployment gap as the accuracy of the full merged model minus that of its rank-\(16\) adapter.
We report both the average gap over the two tasks and the average of the absolute gaps.

We consider \(28\) task pairs and \(22\) merge variants, giving \(616\) combinations.
We compute correlations using the \(588\) combinations for which refactorization changes the merged update.
The reconstruction error correlates with the average gap
(\(\rho=\DeploySVDErrorGap{}\)) and with the average of the absolute gaps
(\(\rho=\DeploySVDErrorAbsGap{}\)).
Thus, SVD error describes the effect of compression.
The gap from compression is much smaller than the total drop from merging and is not treated as the primary measure of merge degradation.